\documentclass[conference]{IEEEtran}

\usepackage{cite}
\usepackage{amsmath}
\usepackage{booktabs}
\usepackage{graphicx}
\usepackage{array}
\usepackage{multirow}
\usepackage{url}
\usepackage{xcolor}

\newcommand{\maxrate}[1]{%
  \begingroup\fontfamily{lmr}\fontseries{bx}\selectfont
  \leavevmode\rlap{\kern0.32pt #1}\rlap{\kern0.16pt #1}#1%
  \endgroup}
\newlength{\rqtwoclassw}
\newcommand{\sndrate}[1]{%
  \leavevmode
  \vtop{\offinterlineskip
    \hbox{#1}%
    \kern 0.35pt
    \hrule height 0.18pt
    \kern -0.18pt}}

\graphicspath{{../outputs/cross_model_role_analysis/}{figures/}}

\newcommand{\cosrole}{\ensuremath{\mathrm{COS}}}
\newcommand{\dsrole}{\ensuremath{\mathrm{DS}}}
\newcommand{\shrole}{\ensuremath{\mathrm{Shared}}}
\newcommand{\curole}{\ensuremath{\mathrm{CU}}}
\newcommand{\durole}{\ensuremath{\mathrm{DU}}}
\newcommand{\ndrole}{\ensuremath{\mathrm{ND}}}

\title{Same Diagnosis, Different Evidence Maps:
A ``Rashomon Effect'' in Clinical Evidence Appraisal}

\IEEEoverridecommandlockouts

\author{
\IEEEauthorblockN{
Yining Wu\IEEEauthorrefmark{1},
Pengze Li\IEEEauthorrefmark{2},
Jinrui Fang\IEEEauthorrefmark{1},\\
Cui Tao\IEEEauthorrefmark{2}\textsuperscript{*},
Ying Ding\IEEEauthorrefmark{1}\IEEEauthorrefmark{3}\textsuperscript{*}
}
\IEEEauthorblockA{
\IEEEauthorrefmark{1}School of Computing,
The University of Texas at Austin, Austin, TX, USA\\
\IEEEauthorrefmark{2}Department of Artificial Intelligence and Informatics,
Mayo Clinic, Jacksonville, FL, USA\\
\IEEEauthorrefmark{3}Dell Medical School,
The University of Texas at Austin, Austin, TX, USA
}
\thanks{\textsuperscript{*}Co-corresponding authors:
Cui Tao (tao.cui@mayo.edu) and
Ying Ding (ying.ding@austin.utexas.edu).}

}

\begin{document}
\maketitle

\begin{abstract}
Agreement on a correct diagnosis can conceal disagreement about the evidence
supporting it. We examine this gap across eight large language models on
diagnosis questions from MedQA and MedMCQA. Using Script Concordance
Test--style ratings, we construct finding-by-option evidence maps and
compare them on questions answered correctly by both models in each pair.
Despite shared correct answers, models differed in the relevance, strength,
and diagnostic specificity they assigned to individual findings. Agreement
that a finding supported the correct diagnosis did not ensure agreement on
whether it also supported competing diagnoses. Removing findings rated as
strongly supportive reduced accuracy more than removing those rated as
neutral, suggesting that these appraisals reflected differences in diagnostic
sensitivity. This ``Rashomon effect'' shows that a shared correct answer does
not establish a shared interpretation of clinical evidence.
\end{abstract}


\section{Introduction}
Clinical multiple-choice question (MCQ) accuracy is widely used to assess
medical capabilities of large language models (LLMs) \cite{jin2021medqa,
singhal2023large}. These benchmarks provide a reproducible measure of answer
accuracy, but reveal little about how models interpret the clinical evidence
leading to a diagnosis. Clinical LLM evaluation has therefore expanded to clinician-rated
reasoning, simulated care workflows, and structured clinical cases
\cite{singhal2023large,hager2024evaluation,qiu2025reasoning}. Nevertheless,
answer accuracy remains the predominant evaluation dimension
\cite{bedi2025testing}.

Despite the widespread use of answer accuracy in clinical LLM evaluation, correctness alone does not reveal how a model appraises the clinical findings underlying its diagnosis. Different models can select the same diagnosis while assigning different
diagnostic significance to the same clinical finding: one may view it as
supporting the selected diagnosis, another as uninformative, and a third as
favoring a competing diagnosis. We refer to this as evidence-appraisal disagreement: agreement at the level of the final decision despite disagreement in how the underlying evidence is interpreted. This possibility reflects the Rashomon effect, a classic phenomenon in
machine learning: models with similar predictive performance can assign
different importance to the same inputs
\cite{breiman2001cultures,laberge2023partial}. Outside clinical diagnosis,
models can agree on an output while differing in the inputs they treat as
important \cite{bogaert2026variability,kulmizev2026variation}. Whether evidence-appraisal disagreement also occurs in clinical diagnosis remains unclear.

In differential diagnosis, evidence-appraisal disagreement takes a specific form: the same clinical finding may be interpreted differently in relation to competing diagnostic hypotheses. It may support the correct diagnosis specifically, support several plausible diagnoses, favor a competing diagnosis, or
undermine a competing hypothesis. Answer accuracy cannot tell these
relations apart.

We therefore represent these relations with structured evidence-impact
ratings adapted from the Script Concordance Test (SCT) \cite{charlin2000script}. SCT asks how new clinical information changes
the plausibility of a diagnostic hypothesis
\cite{charlin2000script,fournier2008guidelines,lubarsky2013sct}, and has
recently been used to benchmark LLM clinical reasoning against expert
responses \cite{mccoy2025assessment}. We extend its directional response format to every eligible finding and every answer option. The resulting finding-by-option matrix forms a differential-evidence map. However, the numeric rating vector alone does not directly identify the diagnostic function of a finding, such as whether it specifically supports the correct diagnosis, supports a competing diagnosis, or weakens one. To make these relationships interpretable, we introduce a deterministic six-role framework that maps each rating vector to a diagnostic role. Together, the differential-evidence map and six-role framework provide an analytic method for systematically comparing evidence appraisal across models.

We compare models only on questions that both answered correctly, with a
further analysis of questions answered correctly by all eight models. This design isolates differences in evidence appraisal after controlling for agreement on the final diagnosis.

This study makes three main contributions. First, we introduce an analytic framework that combines finding-by-option differential-evidence maps with a six-role characterization of each finding's diagnostic function. Second, we show that models reaching the same correct diagnosis can assign different relevance, strength, and diagnostic specificity to the same clinical finding. Third, we examine whether models' self-assigned evidence-impact ratings are reflected in their diagnostic behavior through controlled evidence-removal experiments.

\section{Related Work}
\subsection{Clinical LLM Evaluation Beyond Accuracy}
Clinical LLM evaluation has largely emphasized answer correctness.
A systematic review found that 95.4\% evaluated accuracy,
whereas calibration, uncertainty, and deployment considerations were rarely
assessed \cite{bedi2025testing}.
Several studies have broadened this scope.
Singhal et al. supplemented medical question-answering benchmarks with
clinician assessments of factuality, reasoning, potential harm, and bias
\cite{singhal2023large}.
Hager et al. evaluated models in simulated clinical workflows, identifying
limitations in information gathering, laboratory interpretation, and
guideline adherence that examination performance did not capture
\cite{hager2024evaluation}.
More recently, MedR-Bench assessed written reasoning for factual accuracy,
completeness, and efficiency across examination recommendation, diagnosis,
and treatment planning \cite{qiu2025reasoning}.
These approaches extend evaluation from selecting a correct answer to
assessing how models interpret and use clinical information.

\subsection{Cross-Model Disagreement in Evidence Attribution}
Agreement on a prediction does not necessarily imply agreement on its
explanation.
Research on the Rashomon effect examines how similarly performing models can
yield different feature attributions.
Laberge et al. addressed this problem by identifying attribution relationships
that remain consistent across models in a Rashomon set
\cite{laberge2023partial}.
In language modeling, Bogaert et al. compared token-level attributions across
fine-tuned CamemBERT instances in news-versus-opinion classification, showing
that agreement on classification outputs does not ensure agreement on
explanatory tokens \cite{bogaert2026variability}.
They explicitly connected this variability to the Rashomon effect.
Kulmizev et al. examined label and explanation variation within and across
LLMs on natural language inference, finding model-specific judgment patterns
even when model ensembles approximated human label distributions
\cite{kulmizev2026variation}.
These studies distinguish agreement on outcomes from agreement on their
justification.
In clinical diagnosis, this distinction raises the question of whether models
reaching the same correct answer assign similar significance to individual
findings, particularly their ability to distinguish competing diagnoses.

\subsection{Script Concordance and Diagnostic Evidence Appraisal}
SCT assesses clinical reasoning under
uncertainty by examining how additional information changes the plausibility
of a diagnostic hypothesis \cite{charlin2000script}.
Each item links a clinical scenario, a proposed hypothesis, and a new finding;
respondents indicate the direction and strength of the finding's effect on an
ordered scale \cite{fournier2008guidelines}.
Conventional scoring assigns credit according to an expert panel's response
distribution, accommodating variation in expert judgments rather than
requiring unanimous agreement \cite{lubarsky2013sct}.
SCT thus targets a specific component of clinical reasoning: interpreting
evidence in relation to a hypothesis.
McCoy et al. applied SCT to evaluate how LLMs update diagnostic and
therapeutic judgments in response to new clinical information, using
expert-panel responses as the scoring reference
\cite{mccoy2025assessment}.
This literature provides a clinical foundation for assessing
evidence--hypothesis relationships separately from final diagnostic accuracy.

\section{Methods}
\subsection{Study Design}
We investigate three research questions:

\textbf{RQ1: \textbf{Evidence-map concordance.}} When LLMs converge on the same correct diagnosis, to what extent do they construct concordant differential-evidence maps across candidate diagnostic hypotheses?

\textbf{RQ2: Evidence-disagreement patterns.} When those maps disagree, how do their implications differ for the correct diagnosis and competing diagnostic hypotheses?

\textbf{RQ3: Evidence-removal sensitivity.} Are models’ self-assigned evidence-impact ratings associated with how their diagnostic decisions change when the corresponding evidence is removed?

We evaluated each diagnostic MCQ using eight models: four closed-source models, three general-purpose open-source models, and one medically specialized open-source model. Each model first selected one option using a standard MCQ prompt, then provided a
differential-evidence map. The dataset-labeled correct answer is termed the gold option, and the remaining answer choices are termed competing options.

Each question stem is divided into an initial clinical scenario, intermediate sentences, and a final question instruction. Each intermediate sentence is treated as one clinical finding for analysis and is termed an eligible finding. Only eligible findings receive evidence-impact ratings; the initial scenario and final question instruction remain unrated.

To construct these maps, we adapted SCT
\cite{charlin2000script,lubarsky2013sct}. We treated each answer option as a
candidate diagnosis and each eligible finding as new clinical information.
For every finding-option pair, the model rated the change in diagnostic
likelihood on a five-point scale from $-2$ to $+2$. These ratings formed a
numeric finding-by-option matrix, termed a differential-evidence map.

For \textbf{evidence-map concordance}, we compare maps only on questions that both models in a pair answered correctly, with an additional analysis restricted to questions answered correctly by all eight models. Finding-level concordance is measured at three comparison levels: gold-option rating agreement, six-role agreement, and full-vector agreement. \textbf{Evidence-disagreement patterns} are classified separately at each comparison level. For \textbf{evidence-removal sensitivity}, eligible findings are removed according to each model’s own ratings, and changes in diagnostic choice are measured. We additionally illustrate changes in normalized answer-option probabilities using an open-weight model case.
All analyses were conducted separately on MedQA \cite{jin2021medqa} and
MedMCQA \cite{pal2022medmcqa}.

\subsection{Datasets and Models}
We derived candidate cases from the MedQA \cite{jin2021medqa} and MedMCQA \cite{pal2022medmcqa} subsets of MINT \cite{fang2026benchmarking}. We first retained four-option questions that met our definition of diagnostic MCQs and contained at least three eligible findings in the stem. From the resulting eligible pools, we then randomly sampled 200 MedQA and 122 MedMCQA questions for analysis. MedQA comprises United States Medical Licensing
Examination (USMLE)-style clinical vignettes.
MedMCQA comprises multi-subject questions from Indian medical entrance
examinations. The number of eligible findings per question ranged from 3 to
18 (median 7) in MedQA and from 3 to 8 (median 4) in MedMCQA.

The four closed models were GPT-4.1 \cite{openai2025gpt41}, GPT-5.5
\cite{openai2026gpt55}, Claude Sonnet 5 \cite{anthropic2026sonnet5}, and
Claude Opus 4.8 \cite{anthropic2026opus48}. The four open-weight models were
Qwen3-8B, Qwen3-32B \cite{qwen2025qwen3}, Gemma-3-27B-IT
\cite{gemma2025gemma3}, and the medically specialized MedGemma-27B-text-IT
\cite{medgemma2025}.

\subsection{Constructing Differential-Evidence Maps}
We construct each map from SCT-style ratings of how one new finding changes
the likelihood of a diagnostic hypothesis
\cite{charlin2000script,lubarsky2013sct}. In a conventional SCT item, a
respondent first considers a diagnostic hypothesis and then observes one
additional finding. The respondent rates the direction and magnitude of the finding’s effect on the plausibility of the diagnostic hypothesis. Each answer option serves as a diagnostic hypothesis, and each eligible finding serves as the additional clinical information.

For each eligible finding \(i\) and candidate option \(j\), the model receives the initial clinical scenario, finding \(i\), and option \(j\) framed as the diagnostic hypothesis under consideration. It is asked:
\emph{Given the initial clinical scenario, how does this finding affect the plausibility of the diagnostic hypothesis?}
The model assigns
\[
s_{ij}\in\{-2,-1,0,+1,+2\},
\]
with the following anchors:
\begin{itemize}
  \item $-2$: much less likely; strong evidence against the hypothesis;
  \item $-1$: less likely; modest evidence against the hypothesis;
  \item $0$: neither less nor more likely; no meaningful impact;
  \item $+1$: more likely; moderate support for the hypothesis;
  \item $+2$: much more likely; strong support for the hypothesis.
\end{itemize}

For a question with \(m\) eligible findings and \(k\) candidate options, the differential-evidence map is
\[
S \in \{-2,-1,0,+1,+2\}^{m \times k}.
\]
Each eligible finding receives one rating for every candidate option.

\subsection{Six-Role Framework for Finding-Level Evidence Appraisal}
The differential-evidence map preserves the option-level effects of each finding, but the numeric vector itself does not directly identify the finding's diagnostic function. We therefore map each vector to one of six mutually exclusive roles.

Three roles capture \textbf{positive support}: correct-option-specific (\cosrole), when a finding preferentially supports the correct diagnosis; distractor-specific (\dsrole), when it preferentially supports a competing diagnosis; and shared supportive (\shrole), when it provides equally strong positive support for the correct diagnosis and the highest-rated competing diagnosis. Two roles capture \textbf{negative evidence}: correct-undermining (\curole), when a finding weakens the correct diagnosis, and distractor-undermining (\durole), when it weakens a competing diagnosis. Findings that do not exhibit any of these preferential relationships are classified as non-discriminative (\ndrole).

These roles distinguish different mechanisms through which a finding can favor one diagnostic hypothesis over another. For example, \cosrole\ and \durole\ can both favor the correct diagnosis, but \cosrole\ does so by directly supporting it, whereas \durole\ does so by weakening a competing diagnosis. Similarly, \dsrole\ and \curole\ can both favor a competing diagnosis, either by supporting the competing diagnosis or by weakening the correct diagnosis.

Because a single rating vector may satisfy more than one of these relations, we apply the role-assignment rules in a fixed order to obtain a unique label. Positive-support roles are evaluated first, followed by undermining roles, with \ndrole\ assigned otherwise. Thus, a finding that supports the correct diagnosis more strongly than any competing diagnosis is labeled \cosrole even if it also weakens a competing diagnosis.

Formally, each rule is defined using three ratings from the finding's option-level vector: $s_\star$ for the gold option, $s_{\max o}$ for the highest-rated competing option, and $s_{\min o}$ for the lowest-rated competing option. Table~\ref{tab:roles} lists the assignment rules in priority order; the first satisfied rule determines the role. Each finding therefore receives exactly one role.

\begin{table*}[!t]
\caption{Six-role partition of model-implied finding-level evidence.
Here, $s_\star$ is the gold-option rating, and $s_{\max o}$ and $s_{\min o}$
are the highest and lowest competing-option ratings.}
\label{tab:roles}
\centering
\footnotesize
\begin{tabular}{p{0.20\textwidth}p{0.46\textwidth}p{0.26\textwidth}}
\toprule
Role & Clinical interpretation & Assignment rule \\
\midrule
Correct-option-specific (\cosrole) &
Positive evidence supports the correct diagnosis more strongly than any competing diagnosis&
$s_\star\geq1 \land s_\star-s_{\max o}\geq1$ \\
Distractor-specific (\dsrole) &
Positive support preferentially identifies a competing diagnosis&
$s_{\max o}\geq1 \land s_{\max o}-s_\star\geq1$ \\
Shared supportive (\shrole) &
Positive evidence supports the correct diagnosis and the highest-rated competing diagnosis equally&
$s_\star=s_{\max o}\geq1$ \\
Correct-undermining (\curole) &
Negative evidence weakens the correct diagnosis relative to the highest-rated competing diagnosis&
$s_\star\leq-1
\land s_\star<s_{\max o}$ \\
Distractor-undermining (\durole) &
Negative evidence weakens at least one competing diagnosis more than the gold &
$s_{\min o}\leq-1
\land s_\star>s_{\min o}$ \\
Non-discriminative (\ndrole) &
No preferential relation is captured by the preceding roles &
none of the above \\
\bottomrule
\end{tabular}
\end{table*}

\subsection{Cross-Model Evidence-Map Concordance (RQ1)}
Among the eight models, we considered all 28 possible model pairs. For each pair, we compared their differential-evidence maps only on questions that both models answered correctly. We grouped the pairs as closed-closed, open-open, or closed-open according to whether each model was closed or open-weight.

The unit of comparison is one eligible finding. Each model assigns a \(k\)-dimensional rating vector to that finding, with one rating for each candidate option. We report exact-agreement rates at three comparison levels. Each rate is the proportion of eligible findings, pooled across questions answered correctly by both models, for which the two models agree at that comparison level.

Gold-option rating agreement requires the two models to assign the same rating $s_\star$ to the gold option. This comparison assesses whether they agree on how the finding changes the plausibility of the correct diagnosis, without considering ratings for competing options.

Six-role agreement requires the two models to assign the same role from
Table~\ref{tab:roles}. The role depends on $s_\star$ and on its contrast with
the highest- and lowest-rated competing options. Two models can therefore assign the same gold-option rating to a finding but assign it different roles, for example \cosrole\
versus \shrole. The same role does not require the same gold-option rating:
ratings of $+2$ and $+1$ can both yield \cosrole.

Full-vector agreement requires every option rating in the finding’s vector to be identical. This is the strictest agreement criterion. Two models can
share a gold-option rating and even a role while differing in a rating for a competing option.

On questions answered correctly by all eight models, we also report
unanimous agreement at each comparison level. A finding counts as unanimous only when
all eight models match at that comparison level.

The same three agreement measures were also calculated at the question level. A question
counted as a match only when every eligible finding matched at the corresponding comparison level.

\subsection{Taxonomy of Evidence Disagreement (RQ2)}
When two models disagreed on an eligible finding, we classified the disagreement
for the gold-option rating and the full vector, and then for
the the finding’s role. We reused the eligible findings from questions that both
models answered correctly. For a given finding, models may disagree at more than one comparison level, or agree at one level and disagree at another.
Table~\ref{tab:rq2-taxonomy} defines the classes.

When the gold-option ratings differed, the disagreement was classified as magnitude-only change, neutral versus nonzero, or positive versus negative. These three classes cover every case in which the gold-option
ratings differ.

Full-vector mismatches were divided into two classes: distractor-column only, where the gold-option ratings agree but at least one competing-option rating differs; and gold column differs, where the gold-option ratings differ, regardless of whether competing-option ratings also differ. Here, “distractor columns” denotes the competing-option columns, and “gold column” denotes the gold-option column.

The role is the diagnostic direction read from the gold-option rating together
with the strongest and weakest competing ratings. It does not keep every
other cell in the vector. The six roles in Table~\ref{tab:roles} yield 15
unordered transitions, and each transition was assigned to exactly one named
class. Two models can therefore share a gold-option rating and still disagree
in role. 
Sign conflicts in gold-option ratings can occur across different role-disagreement c
.

\begin{table*}[!t]
\caption{Disagreement taxonomy for the gold-option rating, the full
vector, and the sentence role, scored separately. The role is read from the
gold-option rating together with the strongest and weakest competing ratings.
Role transitions are unordered and appear in only one role class.}
\label{tab:rq2-taxonomy}
\centering
\scriptsize
\renewcommand{\arraystretch}{1.12}
\begin{tabular}{@{}
  >{\raggedright\arraybackslash}p{0.07\textwidth}
  >{\raggedright\arraybackslash}p{0.20\textwidth}
  >{\raggedright\arraybackslash}p{0.42\textwidth}
  >{\raggedright\arraybackslash}p{0.23\textwidth}@{}}
\toprule
Layer & Class & Interpretation & Rule or transitions \\
\midrule
Gold & Magnitude-only change &
Both models move the gold diagnosis in the same direction, but they
disagree on how strongly. &
Same sign, different nonzero gold-option rating \\
Gold & Neutral versus nonzero &
One model treats the finding as changing the likelihood of the gold
option; the other treats it as irrelevant. &
One gold rating is $0$ and the other is not \\
Gold & Positive versus negative &
The models assign opposite implications to the same finding for the
gold diagnosis. &
Opposite signs on the gold option \\
\midrule
Vector & Distractor-column only &
The models agree on the gold-option rating but differ on at least one
competing option. &
Same gold rating; at least one other option rating differs \\
Vector & Gold column differs &
The gold-option ratings differ. Remaining option ratings may or may not
also differ. &
The gold-option ratings differ \\
\midrule
Role & Specificity of gold support &
Both models treat the sentence as supporting the gold diagnosis, but they
disagree on whether that support is unique to it. &
\cosrole$\leftrightarrow$\shrole \\
Role & Preferred diagnosis &
Both models treat the sentence as positive evidence, but they disagree on
which diagnosis, if any, it preferentially identifies. &
\cosrole$\leftrightarrow$\dsrole,
\shrole$\leftrightarrow$\dsrole \\
Role & Positive evidence versus none &
One model assigns a supportive role; the other treats the sentence as
non-discriminative. &
\cosrole$\leftrightarrow$\ndrole,
\shrole$\leftrightarrow$\ndrole,
\dsrole$\leftrightarrow$\ndrole \\
Role & Affirmation versus elimination &
One model supports the gold diagnosis. The other weakens a competing
diagnosis. Both readings can favor gold, by affirmation or by exclusion. &
\cosrole$\leftrightarrow$\durole,
\shrole$\leftrightarrow$\durole \\
Role & Gold support versus undermining &
One model reads the sentence as supporting the gold diagnosis; the other
reads it as weakening that diagnosis. &
\cosrole$\leftrightarrow$\curole,
\shrole$\leftrightarrow$\curole \\
Role & Undermining target &
Both models treat the sentence as negative evidence, but they disagree on
whether it primarily weakens the gold diagnosis or a competitor. &
\curole$\leftrightarrow$\durole \\
Role & Undermining versus none &
One model treats the sentence as undermining a diagnosis; the other treats
it as non-discriminative. &
\curole$\leftrightarrow$\ndrole,
\durole$\leftrightarrow$\ndrole \\
Role & Competitor support versus gold undermining &
One model supports a competing diagnosis; the other undermines the gold
diagnosis. Both readings can favor a competitor. &
\dsrole$\leftrightarrow$\curole \\
Role & Distractor support versus undermining &
One model supports a competing diagnosis; the other weakens a competing
diagnosis. &
\dsrole$\leftrightarrow$\durole \\
\bottomrule
\end{tabular}
\end{table*}

\subsection{Self-Assigned Evidence-Impact Ratings and Ablation Effects (RQ3)}
To examine whether models' self-assigned evidence-impact ratings were
associated with diagnostic changes following evidence removal, we performed
self-ablation on questions each model initially answered correctly.
Using each model's ratings relative to the gold option, we defined four
deletion conditions: removing eligible sentences rated 0, rated $+1$, rated
$+2$, or rated $+1$ and $+2$ together.
The opening scenario and question were retained in all conditions.
Accuracy was calculated only for questions with at least one sentence
removed.
We compared post-ablation accuracy across conditions to determine whether
removing evidence rated as supportive disrupted diagnostic decisions more
than removing evidence rated as neutral.
For each model, dataset, and deletion condition, we calculated 95\%
percentile intervals from 2,000 question-level bootstrap resamples.

We illustrate this effect with an open-weight model case in which the selected
answer remained unchanged. For this example, we normalized the
log-likelihoods of the four option letters at the answer position using a
softmax transformation, applying the same scoring procedure before and after
ablation:
\begin{equation}
p_k(x)=\frac{\exp(\ell_k(x))}{\sum_{j\in\{A,B,C,D\}}\exp(\ell_j(x))},
\quad k\in\{A,B,C,D\}.
\end{equation}
Here, \(x\) denotes the original or ablated input, and \(\ell_k(x)\) is the
log-likelihood of option letter \(k\) at the answer position.
These probabilities quantify relative preference among the four options;
reported percentages equal \(100p_k(x)\).

\section{Results and Discussion}

The section begins with diagnostic accuracy to establish the jointly correct cases used for comparison. It then examines evidence-map concordance and evidence-disagreement patterns, followed by an illustrative case study. The final analysis evaluates evidence-removal sensitivity to assess whether models' self-assigned evidence-impact ratings are reflected in their diagnostic behavior.

\subsection{Diagnostic Accuracy}
All eight models achieved high diagnostic accuracy on both MedQA and
MedMCQA.
Table~\ref{tab:baseline}(a) reports per-model accuracy on the MedQA
and MedMCQA questions, ranging from 76.0\% to 98.0\% on MedQA and from 86.1\%
to 96.7\% on MedMCQA.
Table~\ref{tab:baseline}(b) lists the both-correct sample
for each of the 28 pairs in Fig.~\ref{fig:rq1}. Those jointly correct sets
contained 137--191 MedQA questions and 99--117 MedMCQA questions. All eight
models were jointly correct on 130 MedQA questions and 95 MedMCQA questions.
Later sections compare evidence maps only on these jointly correct questions.

\begin{table}[!t]
\caption{Diagnostic accuracy and both-correct sample sizes.
(a)~Per-model accuracy, with the number of correct questions on MedQA ($n=200$)
and MedMCQA ($n=122$).
(b)~Questions both models answered correctly, in the same order as
Fig.~\ref{fig:rq1}. Pair labels use 4.1 for GPT-4.1, 5.5 for GPT-5.5,
Son for Claude Sonnet 5, Opus for Claude Opus 4.8, Q8 for Qwen3-8B,
Q32 for Qwen3-32B, Gem for Gemma-3-27B, and MG for MedGemma-27B.}
\label{tab:baseline}
\centering
{\footnotesize (a)}\\[2pt]
\footnotesize
\setlength{\tabcolsep}{0pt}
\begin{tabular*}{\columnwidth}{@{}l@{\extracolsep{\fill}}c@{\hspace{10pt}}c@{}}
\toprule
 & MedQA & MedMCQA \\
\midrule
GPT-4.1 & 96.5\% (193) & 95.1\% (116) \\
GPT-5.5 & 98.0\% (196) & 95.9\% (117) \\
Claude Sonnet 5 & 96.5\% (193) & 94.3\% (115) \\
Claude Opus 4.8 & 97.5\% (195) & 96.7\% (118) \\
Qwen3-8B & 76.0\% (152) & 86.1\% (105) \\
Qwen3-32B & 89.0\% (178) & 90.2\% (110) \\
Gemma-3-27B & 81.5\% (163) & 89.3\% (109) \\
MedGemma-27B & 89.5\% (179) & 93.4\% (114) \\
\bottomrule
\end{tabular*}

\vspace{6pt}
{\footnotesize (b)}\\[2pt]
\scriptsize
\setlength{\tabcolsep}{0pt}
\begin{tabular*}{\columnwidth}{%
  @{}l@{\hspace{5pt}}c@{\hspace{5pt}}c%
  @{\extracolsep{\fill}}l%
  @{\extracolsep{0pt}\hspace{5pt}}c@{\hspace{5pt}}c@{}}
\toprule
Pair & MedQA & MedMCQA & Pair & MedQA & MedMCQA \\
\midrule
\multicolumn{6}{@{}l}{Closed-closed} \\
4.1--5.5 & 191 & 114 & 4.1--Son & 188 & 113 \\
4.1--Opus & 190 & 115 & 5.5--Son & 191 & 115 \\
5.5--Opus & 191 & 117 & Son--Opus & 191 & 115 \\
\midrule
\multicolumn{6}{@{}l}{Closed-open} \\
4.1--Q8 & 150 & 104 & 4.1--Q32 & 175 & 109 \\
4.1--Gem & 161 & 106 & 4.1--MG & 175 & 113 \\
5.5--Q8 & 151 & 104 & 5.5--Q32 & 178 & 109 \\
5.5--Gem & 163 & 106 & 5.5--MG & 177 & 114 \\
Son--Q8 & 149 & 103 & Son--Q32 & 175 & 109 \\
Son--Gem & 161 & 105 & Son--MG & 175 & 113 \\
Opus--Q8 & 150 & 104 & Opus--Q32 & 175 & 110 \\
Opus--Gem & 160 & 106 & Opus--MG & 177 & 114 \\
\midrule
\multicolumn{6}{@{}l}{Open-open} \\
Q8--Q32 & 147 & 101 & Q8--Gem & 137 & 99 \\
Q8--MG & 148 & 103 & Q32--Gem & 154 & 104 \\
Q32--MG & 166 & 109 & Gem--MG & 157 & 106 \\
\midrule
\multicolumn{6}{@{}l}{All eight jointly correct: MedQA 130, MedMCQA 95.} \\
\bottomrule
\end{tabular*}
\end{table}

\subsection{Concordance of Differential-Evidence Maps}
\begin{figure*}[!t]
\centering
\includegraphics[width=\textwidth]{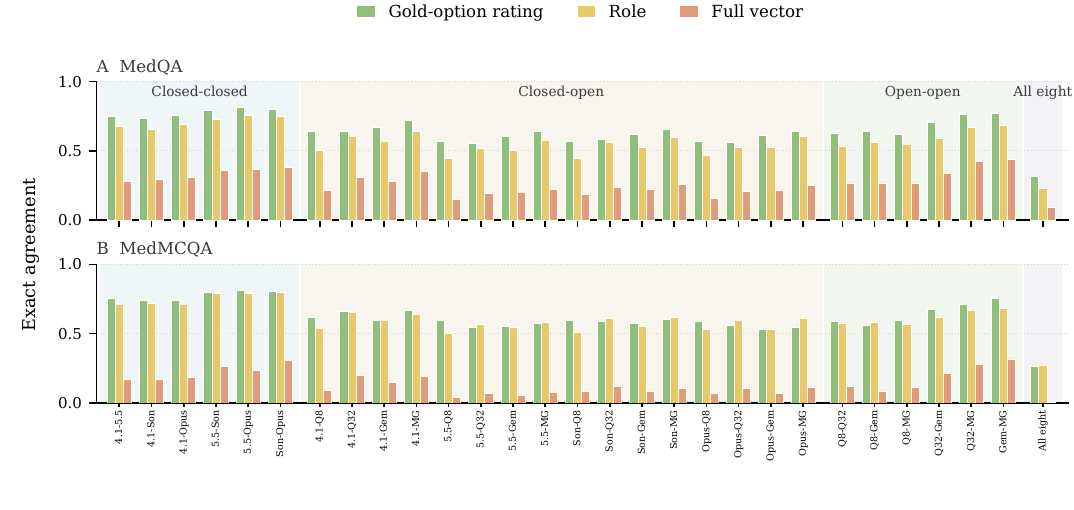}
\caption{Sentence-level exact agreement at three layers. Gold-option rating:
the two models assigned the same $-2$ to $+2$ rating to the gold diagnosis.
Role: they assigned the same role from the six-role partition in
Table~\ref{tab:roles}. Full vector: they assigned identical ratings to every
answer option. The 28 pairwise clusters use questions both models answered
correctly; the final cluster uses the questions answered correctly by all
eight models (MedQA, $n=130$; MedMCQA, $n=95$). Shading distinguishes
closed-closed, closed-open, open-open, and all-eight groups. Tick labels:
4.1, GPT-4.1; 5.5, GPT-5.5; Son, Claude Sonnet 5; Opus, Claude Opus 4.8;
Q8, Qwen3-8B; Q32, Qwen3-32B; Gem, Gemma-3-27B; MG, MedGemma-27B.
(A)~MedQA. (B)~MedMCQA.}
\label{fig:rq1}
\end{figure*}

We next compared differential-evidence maps on the jointly correct
questions. Sentence-level concordance was measured at three layers:
gold-option rating agreement, six-role agreement, and full-vector agreement.
Fig.~\ref{fig:rq1} reports these rates for the 28 pairs,
grouped as closed-closed, open-open, or closed-open.

Gold-option rating agreement was the highest of the three, ranging from 0.53 to 0.82. Six-role agreement was lower, indicating that a shared gold-option rating did not necessarily imply the same diagnostic function. Full-vector agreement was the lowest layer in every pair class and did not exceed 0.44, as competing-option ratings often differed even when the gold-option rating and role matched.

Closed-closed pairs were the most concordant on gold-option ratings and
roles. Closed-open pairs were the least concordant. Open-open pairs were
intermediate on those two layers. Full-vector agreement remained low in
every pair class.

On the 130 MedQA and 95 MedMCQA questions answered correctly by all eight
models, a unanimous full vector occurred for only 0.088 and 0.003 of
sentences. Unanimous gold-option ratings (0.315 and 0.267) and unanimous roles
(0.230 and 0.272) were higher, but remained far from complete.

Whole-question agreement was much lower at all three layers.
Whole-question gold-option agreement ranged from 0.05 to 0.25 on MedQA and
from 0.11 to0 .48 on MedMCQA. Whole-question role agreement was lower.
A fully identical evidence map occurred for at most 0.02 of questions.
A shared correct diagnosis therefore did not imply a shared
differential-evidence map.

\subsection{Sources of Evidence-Map Disagreement}
\begin{figure*}[!t]
\centering
\includegraphics[width=\textwidth]{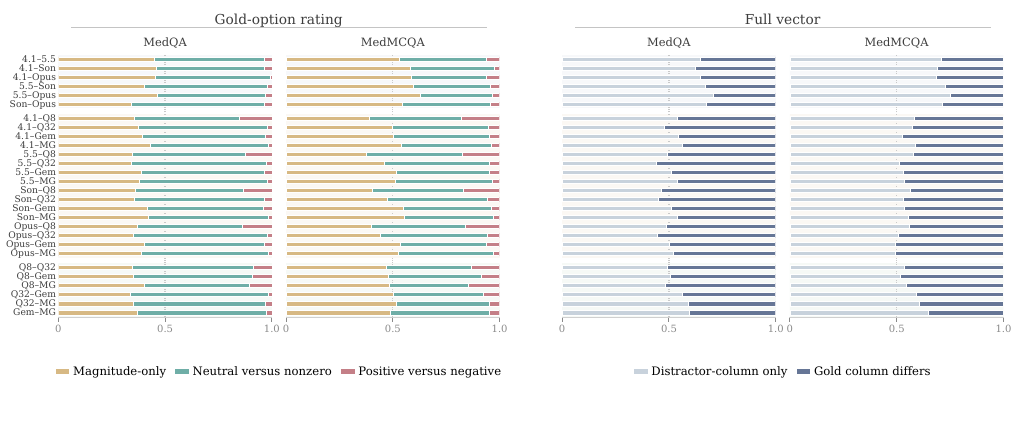}
\caption{Composition of gold-option and full-vector mismatches for the 28
pairs in Fig.~\ref{fig:rq1} order. Gold-option mismatches are divided into
Magnitude-only, Neutral versus nonzero, and Positive versus negative;
full-vector mismatches are divided into Distractor-column only and Gold
column differs. Each cell is a 100\% stack over sentences that disagreed at
that layer. The left and right panels show MedQA and MedMCQA, respectively,
within each layer.}
\label{fig:rq2-layers}
\end{figure*}

Agreement at one concordance layer did not imply agreement at the others.
A sentence could share a gold-option rating and still differ on a competing
diagnosis. We therefore typed mismatches in the gold-option rating and the
full vector before turning to the role
(Table~\ref{tab:rq2-taxonomy}).
Fig.~\ref{fig:rq2-layers} shows how those gold-option and vector mismatches
break down for every pair. The role is the diagnostic direction read from
the gold-option rating together with the strongest and weakest competing ratings.

On the gold-option layer, most mismatches reflected differences in
relevance or magnitude rather than direction.
Across both datasets and all model pairs in Fig.~\ref{fig:rq2-layers},
Neutral versus nonzero and Magnitude-only accounted for the majority of
mismatches, whereas Positive versus negative was consistently the least
common category.
In other words, models more often disagreed on whether a finding was
informative, or on how strongly it supported the gold diagnosis, than on
whether it supported or opposed that diagnosis.
Although rare, Positive versus negative mismatches represent a qualitatively
different failure mode because the two models assign opposite directional
implications to the same finding.

On the vector layer, most mismatches preserved agreement on the
gold-option rating and arose only from differences in the distractor
columns.
Distractor-column-only mismatches were the majority for every
closed-closed pair.
Among closed-open pairs, however, gold-column differences became more
prominent and, in some cases, exceeded distractor-column-only mismatches.

Role disagreements were concentrated within the positive-evidence
branch of the taxonomy (Table~\ref{tab:rq2-taxonomy}).
The dominant class, Specificity of gold support, reflects disagreement
over whether a supportive finding uniquely favors the gold diagnosis or is
shared with a competing diagnosis (\cosrole$\leftrightarrow$\shrole).
Other common disagreements similarly concerned which diagnosis positive
evidence favored or whether the evidence was diagnostically informative at
all, whereas disagreements involving undermining roles were consistently
rare.
Thus, models often agreed on the broad evidential orientation of a
sentence but still differed on its diagnostic specificity and target.
This distinction is meaningful for differential diagnosis: evidence that
generally supports several plausible diagnoses plays a different role from
evidence that selectively favors the gold diagnosis over competing
alternatives.

\begin{table*}[!t]
\caption{Role-layer disagreement for the 28 pairs.
Rows are classes; columns are pairs in Fig.~\ref{fig:rq1} order.
(a)~MedQA.
(b)~MedMCQA.
Each cell is the number of sentences in that role-disagreement class divided
by all eligible sentences in the pair's both-correct questions. Classes are
exclusive and therefore sum to the overall role-disagreement rate, not to 1.
Bold marks the highest class for that pair; an underline marks the second-highest.}
\label{tab:rq2-role}
\centering
\settowidth{\rqtwoclassw}{\tiny Gold support versus undermining}%
{\footnotesize (a) MedQA}\\[2pt]
\resizebox{\textwidth}{!}{\tiny
\setlength{\tabcolsep}{1.15pt}
\begin{tabular}{@{}>{\raggedright\arraybackslash}p{\dimexpr\rqtwoclassw+0.4pt\relax}@{\hspace{2pt}}* {6}{c}@{\hspace{3.5pt}}* {16}{c}@{\hspace{3.5pt}}* {6}{c}@{}}
\toprule
\multicolumn{1}{c}{} & \multicolumn{6}{c}{Closed-closed} & \multicolumn{16}{c}{Closed-open} & \multicolumn{6}{c}{Open-open} \\
\cmidrule(lr){2-7} \cmidrule(lr){8-23} \cmidrule(lr){24-29}
Class & \rotatebox{90}{\tiny 4.1--5.5} & \rotatebox{90}{\tiny 4.1--Son} & \rotatebox{90}{\tiny 4.1--Opus} & \rotatebox{90}{\tiny 5.5--Son} & \rotatebox{90}{\tiny 5.5--Opus} & \rotatebox{90}{\tiny Son--Opus} & \rotatebox{90}{\tiny 4.1--Q8} & \rotatebox{90}{\tiny 4.1--Q32} & \rotatebox{90}{\tiny 4.1--Gem} & \rotatebox{90}{\tiny 4.1--MG} & \rotatebox{90}{\tiny 5.5--Q8} & \rotatebox{90}{\tiny 5.5--Q32} & \rotatebox{90}{\tiny 5.5--Gem} & \rotatebox{90}{\tiny 5.5--MG} & \rotatebox{90}{\tiny Son--Q8} & \rotatebox{90}{\tiny Son--Q32} & \rotatebox{90}{\tiny Son--Gem} & \rotatebox{90}{\tiny Son--MG} & \rotatebox{90}{\tiny Opus--Q8} & \rotatebox{90}{\tiny Opus--Q32} & \rotatebox{90}{\tiny Opus--Gem} & \rotatebox{90}{\tiny Opus--MG} & \rotatebox{90}{\tiny Q8--Q32} & \rotatebox{90}{\tiny Q8--Gem} & \rotatebox{90}{\tiny Q8--MG} & \rotatebox{90}{\tiny Q32--Gem} & \rotatebox{90}{\tiny Q32--MG} & \rotatebox{90}{\tiny Gem--MG} \\
\midrule
Specificity of gold support & \maxrate{.113} & \maxrate{.129} & \maxrate{.114} & \maxrate{.106} & \maxrate{.103} & \maxrate{.081} & \sndrate{.140} & \sndrate{.107} & \maxrate{.144} & \maxrate{.112} & \maxrate{.158} & \sndrate{.114} & \maxrate{.159} & \sndrate{.128} & \maxrate{.153} & \sndrate{.108} & \maxrate{.156} & \maxrate{.118} & \sndrate{.149} & \sndrate{.116} & \maxrate{.156} & \sndrate{.114} & .114 & \maxrate{.127} & \maxrate{.133} & \sndrate{.116} & \sndrate{.083} & \sndrate{.097} \\
Preferred diagnosis & .062 & .063 & .059 & .039 & .038 & .037 & \maxrate{.141} & .079 & .102 & .061 & \sndrate{.145} & .101 & .110 & .062 & \sndrate{.149} & .094 & .100 & .060 & \maxrate{.152} & .099 & \sndrate{.122} & .062 & \sndrate{.118} & \maxrate{.127} & .117 & .069 & .067 & .062 \\
Positive evidence versus none & \sndrate{.076} & \sndrate{.070} & \sndrate{.071} & \sndrate{.058} & \sndrate{.048} & \sndrate{.053} & .111 & \maxrate{.117} & \sndrate{.109} & \sndrate{.111} & .133 & \maxrate{.145} & \sndrate{.122} & \maxrate{.139} & .126 & \maxrate{.132} & \sndrate{.111} & \maxrate{.118} & .129 & \maxrate{.145} & .116 & \maxrate{.144} & \maxrate{.130} & \sndrate{.108} & \sndrate{.122} & \maxrate{.122} & \maxrate{.096} & \maxrate{.108} \\
Affirmation versus elimination & .022 & .028 & .031 & .032 & .018 & .038 & .028 & .042 & .017 & .019 & .028 & .049 & .023 & .025 & .032 & .037 & .024 & .018 & .033 & .062 & .024 & .028 & .022 & .021 & .018 & .019 & .007 & .008 \\
Gold support versus undermining & .003 & .004 & .001 & .001 & .002 & .002 & .013 & .005 & .003 & .004 & .013 & .006 & .007 & .006 & .014 & .008 & .006 & .006 & .014 & .006 & .006 & .005 & .006 & .009 & .008 & .004 & .005 & .004 \\
Undermining target & .001 & .001 & .002 & .001 & .003 & .001 & .004 & .002 & .004 & .002 & .004 & .003 & .002 & .001 & .003 & .002 & .003 & .001 & .002 & .002 & .002 & .000 & .008 & .002 & .003 & .006 & .005 & .002 \\
Undermining versus none & .037 & .037 & .024 & .031 & .023 & .033 & .052 & .038 & .043 & .046 & .067 & .058 & .057 & .057 & .062 & .051 & .054 & \sndrate{.070} & .047 & .042 & .036 & .040 & .061 & .028 & .042 & .044 & .062 & .021 \\
Competitor support versus gold undermining & .002 & .001 & .001 & .001 & .001 & .001 & .002 & .002 & .000 & .000 & .002 & .000 & .002 & .002 & .001 & .000 & .002 & .002 & .000 & .000 & .002 & .001 & .003 & .004 & .000 & .001 & .001 & .000 \\
Distractor support versus undermining & .006 & .008 & .007 & .004 & .006 & .004 & .004 & .002 & .013 & .005 & .007 & .008 & .011 & .006 & .011 & .009 & .021 & .008 & .008 & .004 & .009 & .005 & .006 & .016 & .006 & .026 & .004 & .013 \\
\bottomrule
\end{tabular}}\par
\vspace{12pt}
{\footnotesize (b) MedMCQA}\\[2pt]
\resizebox{\textwidth}{!}{\tiny
\setlength{\tabcolsep}{1.15pt}
\begin{tabular}{@{}>{\raggedright\arraybackslash}p{\dimexpr\rqtwoclassw+0.4pt\relax}@{\hspace{2pt}}* {6}{c}@{\hspace{3.5pt}}* {16}{c}@{\hspace{3.5pt}}* {6}{c}@{}}
\toprule
\multicolumn{1}{c}{} & \multicolumn{6}{c}{Closed-closed} & \multicolumn{16}{c}{Closed-open} & \multicolumn{6}{c}{Open-open} \\
\cmidrule(lr){2-7} \cmidrule(lr){8-23} \cmidrule(lr){24-29}
Class & \rotatebox{90}{\tiny 4.1--5.5} & \rotatebox{90}{\tiny 4.1--Son} & \rotatebox{90}{\tiny 4.1--Opus} & \rotatebox{90}{\tiny 5.5--Son} & \rotatebox{90}{\tiny 5.5--Opus} & \rotatebox{90}{\tiny Son--Opus} & \rotatebox{90}{\tiny 4.1--Q8} & \rotatebox{90}{\tiny 4.1--Q32} & \rotatebox{90}{\tiny 4.1--Gem} & \rotatebox{90}{\tiny 4.1--MG} & \rotatebox{90}{\tiny 5.5--Q8} & \rotatebox{90}{\tiny 5.5--Q32} & \rotatebox{90}{\tiny 5.5--Gem} & \rotatebox{90}{\tiny 5.5--MG} & \rotatebox{90}{\tiny Son--Q8} & \rotatebox{90}{\tiny Son--Q32} & \rotatebox{90}{\tiny Son--Gem} & \rotatebox{90}{\tiny Son--MG} & \rotatebox{90}{\tiny Opus--Q8} & \rotatebox{90}{\tiny Opus--Q32} & \rotatebox{90}{\tiny Opus--Gem} & \rotatebox{90}{\tiny Opus--MG} & \rotatebox{90}{\tiny Q8--Q32} & \rotatebox{90}{\tiny Q8--Gem} & \rotatebox{90}{\tiny Q8--MG} & \rotatebox{90}{\tiny Q32--Gem} & \rotatebox{90}{\tiny Q32--MG} & \rotatebox{90}{\tiny Gem--MG} \\
\midrule
Specificity of gold support & \maxrate{.131} & \maxrate{.128} & \maxrate{.131} & \maxrate{.107} & \maxrate{.105} & \maxrate{.081} & \maxrate{.168} & \maxrate{.128} & \maxrate{.146} & \maxrate{.126} & \maxrate{.166} & \maxrate{.131} & \maxrate{.178} & \maxrate{.143} & \maxrate{.170} & \maxrate{.117} & \maxrate{.172} & \maxrate{.133} & \maxrate{.161} & \maxrate{.121} & \maxrate{.180} & \maxrate{.135} & \maxrate{.136} & \sndrate{.128} & \maxrate{.146} & \maxrate{.140} & \maxrate{.122} & \maxrate{.126} \\
Preferred diagnosis & \sndrate{.056} & \sndrate{.072} & \sndrate{.051} & .028 & \sndrate{.032} & \sndrate{.037} & \sndrate{.122} & \sndrate{.081} & \sndrate{.111} & \sndrate{.081} & \sndrate{.149} & \sndrate{.122} & \sndrate{.131} & \sndrate{.095} & \sndrate{.150} & \sndrate{.108} & \sndrate{.136} & \sndrate{.096} & \sndrate{.140} & \sndrate{.094} & \sndrate{.150} & .084 & \sndrate{.131} & \maxrate{.143} & \sndrate{.133} & \sndrate{.086} & \sndrate{.076} & \sndrate{.082} \\
Positive evidence versus none & .049 & .027 & .040 & \sndrate{.031} & .030 & .028 & .056 & .049 & .064 & .056 & .070 & .074 & .070 & .093 & .049 & .060 & .052 & .071 & .060 & .071 & .065 & \sndrate{.086} & .042 & .060 & .058 & .074 & .055 & .058 \\
Affirmation versus elimination & .027 & .029 & .040 & .022 & .028 & .031 & .058 & .049 & .040 & .040 & .060 & .071 & .035 & .042 & .053 & .057 & .038 & .031 & .063 & .080 & .040 & .051 & .035 & .033 & .024 & .021 & .021 & .007 \\
Gold support versus undermining & .007 & .002 & .011 & .004 & .000 & .007 & .017 & .012 & .007 & .009 & .012 & .014 & .009 & .009 & .015 & .014 & .005 & .009 & .014 & .018 & .009 & .009 & .025 & .005 & .015 & .014 & .007 & .005 \\
Undermining target & .002 & .004 & .000 & .002 & .000 & .002 & .005 & .005 & .000 & .004 & .002 & .005 & .000 & .002 & .000 & .005 & .000 & .007 & .000 & .000 & .000 & .004 & .005 & .003 & .000 & .000 & .011 & .005 \\
Undermining versus none & .011 & .009 & .011 & .007 & .009 & .013 & .022 & .023 & .014 & .036 & .024 & .011 & .021 & .024 & .027 & .016 & .014 & .024 & .024 & .018 & .019 & .018 & .035 & .020 & .044 & .026 & .032 & .019 \\
Competitor support versus gold undermining & .000 & .000 & .000 & .000 & .002 & .000 & .000 & .000 & .002 & .004 & .000 & .002 & .000 & .000 & .002 & .000 & .002 & .002 & .002 & .000 & .002 & .000 & .005 & .003 & .000 & .005 & .005 & .002 \\
Distractor support versus undermining & .009 & .009 & .007 & .011 & .002 & .000 & .012 & .002 & .019 & .002 & .014 & .005 & .012 & .007 & .024 & .011 & .026 & .011 & .002 & .002 & .005 & .002 & .010 & .022 & .015 & .019 & .002 & .016 \\
\bottomrule
\end{tabular}}
\end{table*}

\subsection{Case Study}
\begin{figure}[!t]
\centering
\includegraphics[width=\columnwidth]{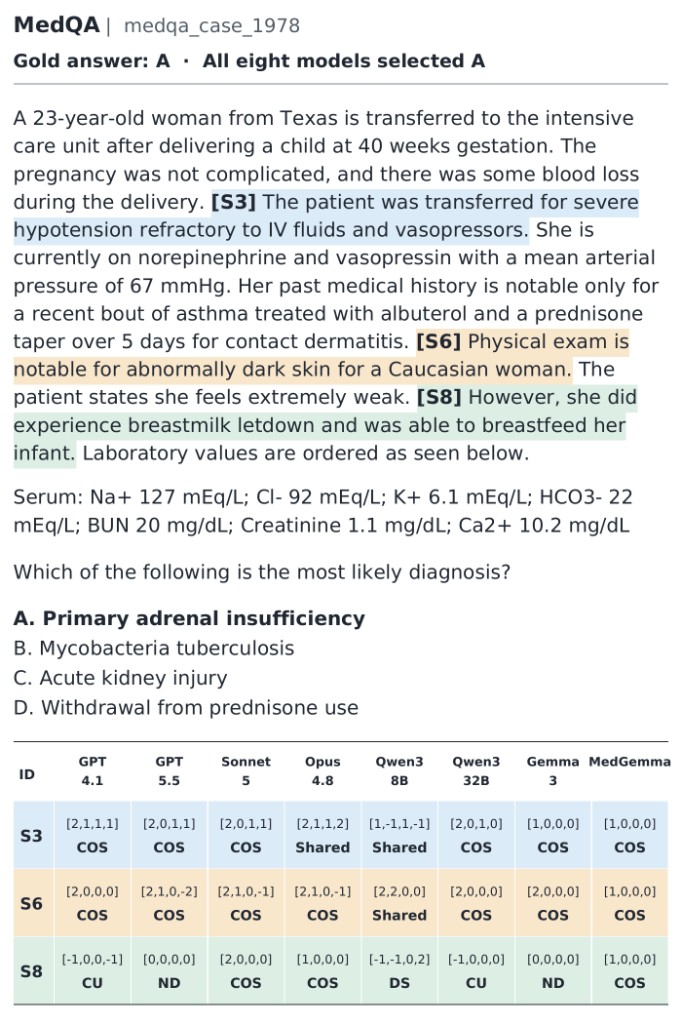}
\caption{Full stem and eight-model maps for three sentences from a
jointly correct MedQA question.
Each cell gives the $-2$ to $+2$ rating vector for candidate diagnoses A--D
and the implied role.
Highlighted spans in the stem match the matrix rows.}
\label{fig:case1978}
\end{figure}

Fig.~\ref{fig:case1978} uses a MedQA case to illustrate how models can
reach the same correct answer while constructing different evidence maps.
Although all eight models selected the gold option, the highlighted
sentences disagree in the specificity of support, in the ratings of
competing diagnoses, and in the direction of the gold-option rating.

For the third sentence (S3), all models assign positive evidence to the
gold option, but they disagree at the role layer about the specificity of
that support.
Some maps treat refractory shock as support specific to primary adrenal
insufficiency, whereas others also assign positive evidence to a competing
option and therefore classify the sentence as shared support.

The sixth sentence (S6) shows why agreement at the gold-option layer does
not ensure agreement across the full option-level vector.
Every model assigns dark skin a positive score for primary adrenal
insufficiency, but their ratings of tuberculosis and steroid withdrawal
differ.
These vector differences also produce a role-layer distinction for one
model, while substantial disagreement remains even among models sharing
the same \cosrole\ label.

The disagreement becomes more fundamental in the eighth sentence (S8),
where models differ on the direction of evidence for the gold option
itself.
Successful lactation is judged to support primary adrenal insufficiency,
oppose it, or provide no diagnostic evidence.
The resulting vectors and roles consequently diverge as well, with one
model assigning the sentence specific support for a competing diagnosis.
This pattern corresponds to the less common directional conflict in
Fig.~\ref{fig:rq2-layers}, in which the same finding reverses which
diagnosis it favors.

This example does not adjudicate the medically correct evidence map.
It demonstrates that a shared correct answer can conceal disagreement
ranging from the specificity of otherwise consistent support to a direct
reversal in evidential direction.

\subsection{Diagnostic Changes Following Self-Ablation}
\begin{figure}[!t]
\centering
\includegraphics[width=\columnwidth]{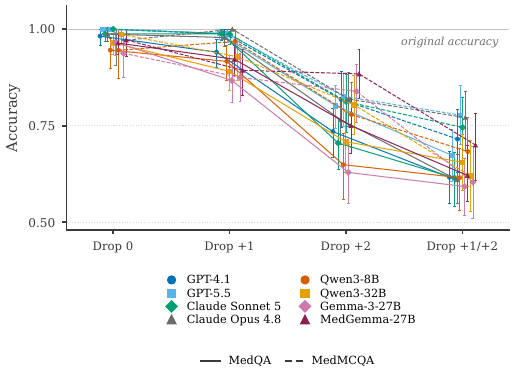}
\caption{Accuracy after removing sentences the same model rated 0,
$+1$, $+2$, or both $+1$ and $+2$ for the gold option.
The cohort is questions the model originally answered correctly, so
original accuracy is $1.0$.
Each condition includes only questions for which at least one sentence was
removed. Colors identify models.
Solid lines are MedQA; dashed lines are MedMCQA.
Vertical segments are 95\% percentile intervals from 2,000 question-level
bootstrap resamples.}
\label{fig:rq3}
\end{figure}

Self-ablation revealed greater diagnostic sensitivity to evidence rated as
strongly supportive than to evidence rated as neutral or weakly supportive
(Fig.~\ref{fig:rq3}).
Among questions each model initially answered correctly, accuracy remained
at 94\%--100\% after removing sentences rated 0 and 87\%--100\% after
removing those rated $+1$, but declined to 63\%--88\% after removing
sentences rated $+2$ and 59\%--78\% after removing both $+1$ and $+2$
sentences.
This pattern suggests that models' support ratings captured differences in
the importance of evidence to their diagnostic decisions.

\begin{figure}[!t]
\centering
\includegraphics[width=\columnwidth]{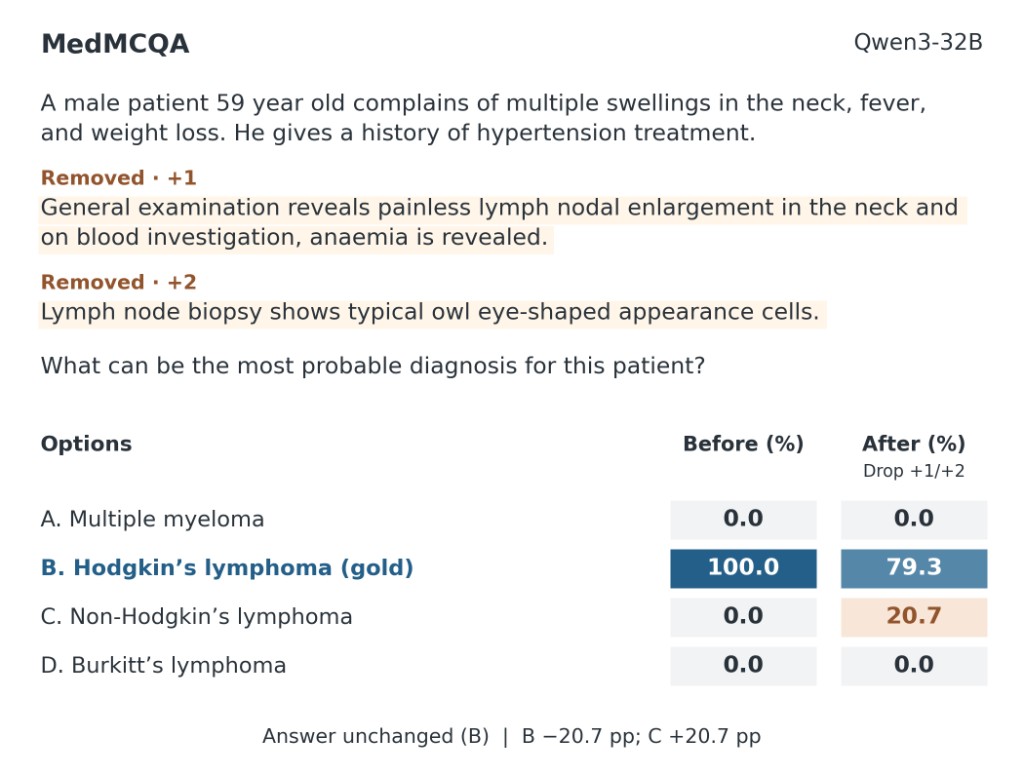}
\caption{One MedMCQA question in which Qwen3-32B kept its original answer
after removal of sentences it rated $+1$ or $+2$ on the gold option.
Highlighted sentences were removed.
The table gives probabilities normalized across the four answer-option
letters before and after deletion.}
\label{fig:rq3-example}
\end{figure}

An unchanged answer does not necessarily indicate that a model is unaffected
by evidence removal.
In the MedMCQA example shown in Fig.~\ref{fig:rq3-example}, Qwen3-32B
retained the gold option after the two sentences it had rated $+1$ and $+2$
were removed, but the normalized probability assigned to that option fell
from approximately 100\% to 79.3\%, while that of the strongest alternative
rose to 20.7\%.
Evidence removal thus weakened the model's preference for the gold option
without changing its final selection, an effect not captured by answer-level
accuracy.

\section{Limitations}
Several limitations should be considered when interpreting these findings.
First, each question was answered once and each evidence map was elicited
from a single model run. Because both answer selection and evidence ratings
may vary across repeated runs, the observed disagreements reflect one
realization of model behavior rather than stable, reproducible differences in
how models interpret the same case.

Second, the evidence ratings and derived roles were not independently
validated by clinicians. The benchmark answer keys identify the correct
option but do not establish how individual findings should affect each
candidate diagnosis. Our analysis therefore characterizes where models
differ in their appraisal of evidence, but cannot determine which appraisal
is clinically preferable.

Finally, both MedQA and MedMCQA are public benchmarks on which the evaluated
models achieved high accuracy. Some questions may have appeared in model
pretraining or related training data. Such exposure could make agreement on
the correct answer less informative about how models would appraise
previously unseen clinical cases and may also affect the disagreement
patterns observed among jointly correct responses.

\section{Conclusion}
This study shows that agreement on the correct diagnosis does not necessarily
imply agreement on how the underlying clinical evidence is interpreted.
Across eight LLMs, differential-evidence maps revealed substantial variation
in whether findings were considered informative, how strongly they supported
the gold diagnosis, and whether that support was specific to the gold
diagnosis or shared with competing alternatives. Self-ablation further showed
that findings assigned stronger supportive ratings had greater influence on
diagnostic accuracy than findings rated as neutral. Clinically, these results
suggest that models reaching the same correct diagnosis may still rely on
meaningfully different patterns of evidence appraisal. Evaluating clinical
LLMs may therefore require assessing not only diagnostic accuracy, but also
whether the evidence underlying their decisions is interpreted in a
clinically coherent and reliable manner.


\begin{thebibliography}{00}
\bibitem{jin2021medqa}
D. Jin, E. Pan, N. Oufattole, W.-H. Weng, H. Fang, and P. Szolovits,
``What disease does this patient have? A large-scale open domain question
answering dataset from medical exams,'' \emph{Applied Sciences}, vol. 11,
no. 14, Art. no. 6421, 2021, doi: 10.3390/app11146421.

\bibitem{pal2022medmcqa}
A. Pal, L. K. Umapathi, and M. Sankarasubbu,
``MedMCQA: A large-scale multi-subject multi-choice dataset for medical domain
question answering,'' in \emph{Proc. Conf. Health, Inference, Learn.}, 2022,
pp. 248--260.

\bibitem{openai2025gpt41}
OpenAI, ``Introducing GPT-4.1 in the API,'' 2025. [Online]. Available:
\url{https://openai.com/index/gpt-4-1/}

\bibitem{openai2026gpt55}
OpenAI, ``Introducing GPT-5.5,'' 2026. [Online]. Available:
\url{https://openai.com/index/introducing-gpt-5-5/}

\bibitem{anthropic2026sonnet5}
Anthropic, ``Introducing Claude Sonnet 5,'' 2026. [Online]. Available:
\url{https://www.anthropic.com/news/claude-sonnet-5}

\bibitem{anthropic2026opus48}
Anthropic, ``Introducing Claude Opus 4.8,'' 2026. [Online]. Available:
\url{https://www.anthropic.com/news/claude-opus-4-8}

\bibitem{qwen2025qwen3}
Qwen Team, ``Qwen3 technical report,'' arXiv:2505.09388, 2025.

\bibitem{gemma2025gemma3}
Gemma Team, ``Gemma 3 technical report,'' arXiv:2503.19786, 2025.

\bibitem{medgemma2025}
Google Research and Google DeepMind, ``MedGemma technical report,''
arXiv:2507.05201, 2025.

\bibitem{singhal2023large}
K. Singhal \emph{et al.}, ``Large language models encode clinical
knowledge,'' \emph{Nature}, vol. 620, pp. 172--180, 2023.

\bibitem{bedi2025testing}
S. Bedi \emph{et al.}, ``Testing and evaluation of health care applications
of large language models: A systematic review,'' \emph{JAMA}, vol. 333,
no. 4, pp. 319--328, 2025, doi: 10.1001/jama.2024.21700.

\bibitem{hager2024evaluation}
P. Hager \emph{et al.}, ``Evaluation and mitigation of the limitations of
large language models in clinical decision-making,'' \emph{Nature Medicine},
vol. 30, pp. 2613--2622, 2024,
doi: 10.1038/s41591-024-03097-1.

\bibitem{qiu2025reasoning}
P. Qiu \emph{et al.}, ``Quantifying the reasoning abilities of LLMs on
clinical cases,'' \emph{Nature Communications}, vol. 16, Art. no. 9799,
2025, doi: 10.1038/s41467-025-64769-1.

\bibitem{breiman2001cultures}
L. Breiman, ``Statistical modeling: The two cultures,''
\emph{Statistical Science}, vol. 16, no. 3, pp. 199--231, 2001,
doi: 10.1214/ss/1009213726.

\bibitem{laberge2023partial}
G. Laberge, Y. Pequignot, A. Mathieu, F. Khomh, and M. Marchand,
``Partial order in chaos: Consensus on feature attributions in the Rashomon
set,'' \emph{Journal of Machine Learning Research}, vol. 24, no. 364,
pp. 1--50, 2023.

\bibitem{bogaert2026variability}
J. Bogaert, L. Escouflaire, A. Descampe, C. Fairon,
M.-C. de Marneffe, and F.-X. Standaert, ``Explanation variability in text
classification: Humans vs. LLMs,'' \emph{Computational Linguistics},
pp. 1--31, 2026, doi: 10.1162/coli.a.624.

\bibitem{kulmizev2026variation}
A. Kulmizev, E. Lombart, P. Watrin, and M.-C. de Marneffe,
``Label and explanation variation in LLM-based annotation: A case study in
natural language inference,'' in \emph{Proc. 64th Annu. Meeting Assoc.
Comput. Linguistics}, 2026, pp. 16526--16543,
doi: 10.18653/v1/2026.acl-long.752.

\bibitem{charlin2000script}
B. Charlin, L. Roy, C. Brailovsky, F. Goulet, and C. P. M. van der Vleuten,
``The Script Concordance test: A tool to assess the reflective clinician,''
\emph{Teaching and Learning in Medicine}, vol. 12, no. 4, pp. 189--195,
2000, doi: 10.1207/S15328015TLM1204\_5.

\bibitem{fournier2008guidelines}
J.-P. Fournier, A. Demeester, and B. Charlin, ``Script Concordance Tests:
Guidelines for construction,'' \emph{BMC Medical Informatics and Decision
Making}, vol. 8, Art. no. 18, 2008,
doi: 10.1186/1472-6947-8-18.

\bibitem{lubarsky2013sct}
S. Lubarsky, V. Dory, P. Duggan, R. Gagnon, and B. Charlin,
``Script concordance testing: From theory to practice: AMEE Guide No. 75,''
\emph{Medical Teacher}, vol. 35, no. 3, pp. 184--193, 2013.

\bibitem{mccoy2025assessment}
L. G. McCoy \emph{et al.}, ``Assessment of large language models in clinical
reasoning: A novel benchmarking study,'' \emph{NEJM AI}, vol. 2, no. 10,
2025, doi: 10.1056/AIDBP2500120.

\bibitem{fang2026benchmarking}
J. Fang, R. Chen, X. Yang, J. Yu, J. Xu, A. Vinod, W. Shi, T. Chen,
H. Ji, C. Zhai, et al.,
``Benchmarking multi-turn medical diagnosis: Hold, lure, and self-correction,''
\emph{arXiv preprint arXiv:2604.04325}, 2026.

\end{thebibliography}
\end{document}